# Engineering Public Health Data Readiness for AI-Enabled Decisions: A Mission-Driven, Decision-Specific and Equity-Aware Framework

**Nikolay Lipskiy[1,*], Stephen V. Flowerday[2] and Dmitri Kharchevnikov[3]**

[1] Center for Applied Medical AI (CAMA), Atlanta, USA; nick.lipskiy@camahealth.org

[2] Augusta University, School of Computer and Cyber Sciences, Augusta, USA; sflowerday@augusta.edu

[3] Great Falls College, Montana State University, Great Falls, MT, USA; dkharchevnikov@gfcmsu.edu

*Corresponding author: Nikolay Lipskiy, nick.lipskiy@camahealth.org

**Abstract:** Background: Responsible AI adoption and growing expectations for AI democratization underscore the need for equity-aware implementation in public health. Data that appear adequate in aggregate can be insufficient for particular public health decisions and affected populations. Existing dataset-quality, organizational-readiness, and AI-governance assessments do not necessarily establish decision-specific sufficiency. Methods: We introduce Public Health Digital Mission Engineering (PH-DME), a ten-step methodology integrating mission and requirements engineering with selected principles of critical systems thinking. An integrative, standards-informed review of 95 sources informed 68 candidate requirements spanning 24 data-quality characteristics. Boundary critique examines decision purposes, affected populations, and information needs. Readiness is assessed against predefined criteria, separately from AI justification. Results: Four determination values distinguish demonstrated failure from inability to evaluate. Missing evidence cannot justify population exclusion, and favorable findings cannot offset necessary group-specific failures. A documentary source screen yielded 33 of 43 unevaluable observations. In a constructed case, pooled coverage of 94.1% concealed inadequate coverage of 50% among adults aged 65+. Examination of an alternative decision boundary identified additional population and information needs without altering the original readiness findings. Conclusions: PH-DME makes decision-specific public health data readiness explicit, traceable, equity-aware, and open to boundary reconsideration. The demonstrations are formative; independent and operational validation remain outstanding.

## 1. Introduction

### 1.1. AI implementation and intended use in PH

Public health (PH) is organized societal action to prevent disease, prolong life and promote health [1]. WHO’s essential PH functions (EPHFs) connect population health and equity objectives to surveillance, prevention, protection, services and system stewardship [2] (Figure 1). The framework developed here uses these functions to connect a population health objective to an accountable decision and the information it requires.

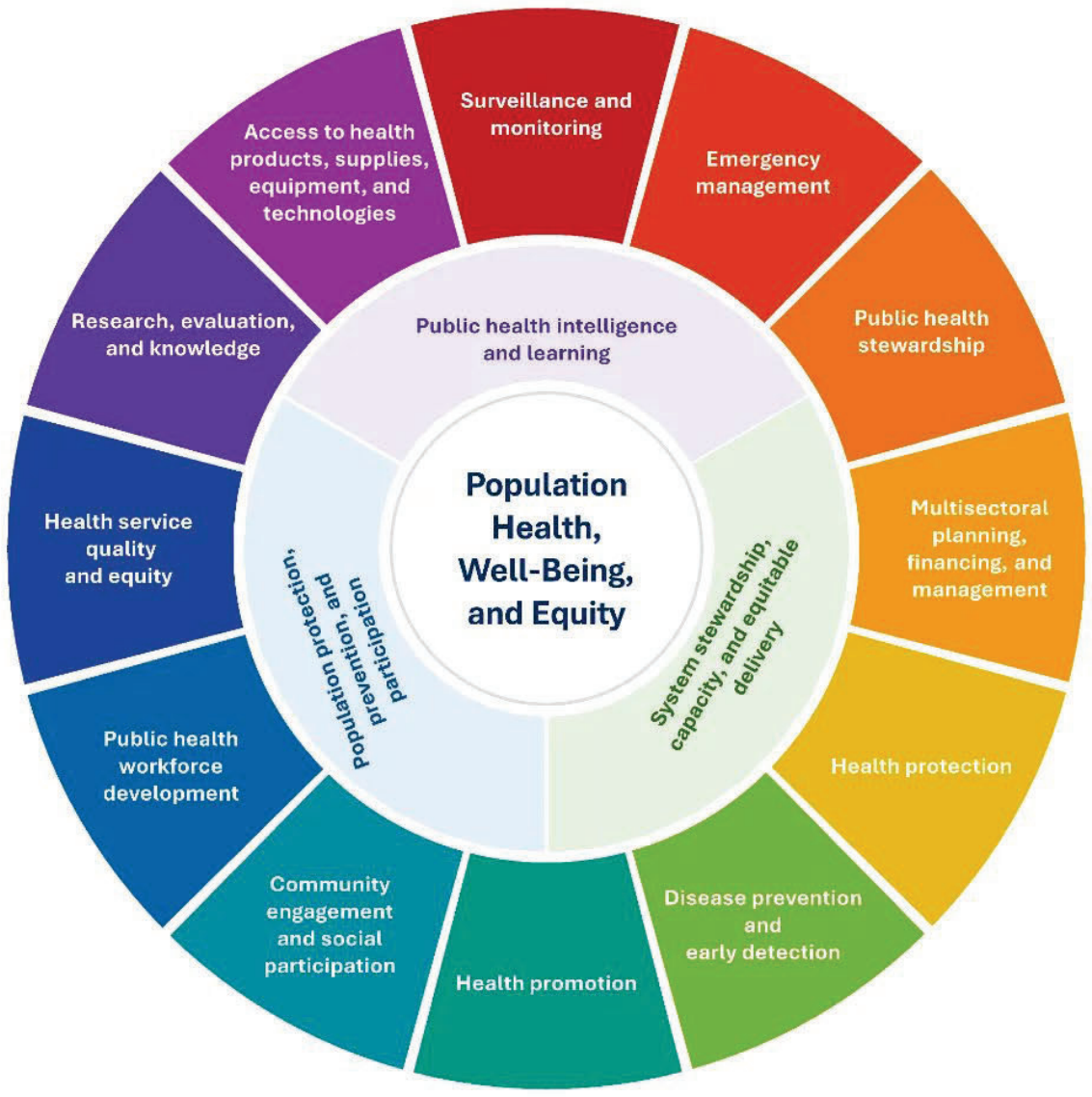

**Figure 1. Essential public health functions as the mission frame for digital public health.** Framework based on World Health Organization (2024) [2].

*Note. The outer ring presents the WHO unified list of 12 essential PH functions, with labels abbreviated for presentation [2]. The three-domain inner grouping and graphical organization are original to this article and represent an author-developed synthesis rather than a WHO classification. The grouping distinguishes PH intelligence and learning; population protection, promotion and participation; and system stewardship, capacity and equity.*

The EPHFs themselves include stewardship and management functions; PH-DME therefore inherits organizational governance and management from its PH mission frame rather than introducing them as separate assumptions. What the EPHFs do not supply is the engineering by which a population health objective becomes a specified operational use, accountable decision and corresponding information and data requirements.

AI is proposed, piloted and used in these activities, including surveillance, forecasting, resource planning and information management [3,4,5,6,7] (Table 1). These uses require different population coverage, resolution, timeliness and evidence. Data adequate for detecting an emerging event may be inadequate for allocating services among named groups. A general claim that data are AI-ready therefore says little about whether they support a particular PH decision.

Democratization of AI involves more than widening access to AI technologies. In public health, it also requires attention to whether AI-enabled decisions adequately address the needs of affected populations, including underserved and potentially overlooked groups. Equity-aware implementation therefore requires both justification of AI use and evidence that the supporting data are sufficient for the intended decision and affected populations.

**Table 1. Illustrative intended uses of AI in PH.**

| Intended PH use | Representative applications | Information or decision supported | Representative sources |
| --- | --- | --- | --- |
| Surveillance and early detection | Outbreak detection, injury nowcasting, anomaly detection | Detect emerging events and trigger investigation or | U.S. Department of Health and Human Services [3]; European Commission [4]; Syrowatka et al. [5] |
| Forecasting and situational awareness | Short-term disease forecasts, epidemic projections, real-time risk estimation | Preparedness, response planning and anticipation of service demand | U.S. Department of Health and Human Services [3]; Syrowatka et al. [5] |
| Health protection and regulatory action | Food-safety inspection targeting, quarantine monitoring | Prioritize inspection, follow-up, enforcement or preventive action | European Commission [4]; Bastani et al. [6]; Ministry of Digital Affairs, Republic of Poland [8] |

| Intended PH use | Representative applications | Information or decision supported | Representative sources |
| --- | --- | --- | --- |
| Resource and service planning | Testing allocation, blood-supply forecasting, capacity planning | Allocate scarce resources across populations, locations or time | U.S. Department of Health and Human Services [3]; European Commission [4]; Bastani et al. [6] |
| Public communication and engagement | Emergency chatbots, social listening, risk communication | Provide guidance, identify information needs and adapt PH communication | U.S. Department of Health and Human Services [3]; European Commission [4]; Government of the Republic of Croatia [9] |
| PH intelligence and information management | Narrative extraction, evidence synthesis, data quality support, information retrieval | Transform heterogeneous information into structured, decision-usable evidence | U.S. Department of Health and Human Services [3]; Syrowatka et al. [5]; Awasthi et al. [7] |

*Note. The groupings are illustrative and author-constructed rather than an established classification. Representative applications were selected from the HHS FY25 AI Use Case Inventory, the 2026 release of the EU Public Sector Tech Watch dataset, and published literature to illustrate different PH purposes and decision contexts. These sources differ in scope and ascertainment and were not used to estimate prevalence, implementation rates, or effectiveness. The selected applications and their supporting references are identified in Supplementary Table S9.*

## 1.2. Decision-specific data readiness: concepts and terminology

A dataset can be assessed for preparedness and task-specific utility [10], an organization for readiness to change [11], and a government for its AI capacity [12]. Because these assessments address different questions, readiness at organizational or government level does not, by itself, show that the data can support a particular PH decision. Here, PH data readiness concerns whether specified data and evidence support an accountable decision and its intended action, for the affected populations, under stated operating conditions and within a defined window. Box 1 gives the definition.

Public Health Digital Mission Engineering (PH-DME) starts with the population health and equity objective. It connects that objective to the essential PH function and operational process, then identifies the accountable decision and derives its information and readiness requirements. Only after its information requirements, expressed as essential elements of information (EEIs), have been stated does the assessor consider an AI-enabled contribution.

A decision can require adequate data without requiring AI, so AI justification and data readiness must be judged separately. Equity enters through the objective and the assessment rules. For every requirement concerning named populations, the assessor evaluates the evidence at the appropriate group resolution. A group remains in scope when its evidence is missing, and satisfactory findings elsewhere cannot offset an adverse finding for that group. Table 2 defines the terms used in this procedure.

**Table 2. Principal terms.**

| Term | Meaning in PH-DME |
| --- | --- |
| PH data readiness | The sufficiency of specified data and evidence for an accountable decision and action, affected populations, operating conditions and window (Box 1). |
| Essential elements of information (EEIs) | The information essential to the accountable decision, stated as information requirements. Each necessary requirement in the profile traces to an EEI (Section 4.2). The term follows ISO 5477 [13], which defines it for emergency preparedness and response. |
| AI-enabled contribution | A machine-based procedure proposed for the authority’s decision process that infers outputs from data. Class B applies when the contribution is justified and specified. Imported estimates remain subject to consumer-side evidence obligations under Classes A/C, including model or release identity, uncertainty and use limitations (Section 4.8). |
| Requirement and assessment domain | A verifiable condition necessary for the use, assessed for each relevant named group or intersection, or overall where subgroup differentiation is not meaningful. |
| Applicability | A prospective, reasoned decision that a requirement is necessary for an assessment domain. Missing evidence cannot justify excluding an in-scope group. Not applicable is not a determination value. |
| Determination | Sufficient, sufficient with conditions, insufficient or not evaluable. The latter distinguishes evidence unable to settle a criterion from evidence establishing failure. |
| Equity-aware assessment | Group-referring requirements are assessed separately for each in-scope named group. Missing evidence cannot remove groups, and satisfactory findings cannot offset an adverse group finding. |

| Term | Meaning in PH-DME |
| --- | --- |
| Contribution status and readiness | Justification status is not considered, under consideration, justified or not justified. Only a justified and specified contribution receives a readiness assessment. Lifecycle stage is recorded separately. |
| Overall outcome | Not ready to proceed, ready to proceed with conditions or ready to proceed, derived from data readiness and any applicable contribution-readiness finding. It does not authorize action. |

## 1.3. Study objective and contributions

The objective of this study is to develop and formatively evaluate a mission-driven, decision-specific, and equity-aware methodology for engineering and assessing public health data readiness.

PH-DME integrates four complementary scientific foundations: public health science establishes population health objectives and institutional responsibilities; critical systems thinking supports the examination of decision and population boundaries; mission and requirements engineering translate these objectives and boundaries into traceable information and data requirements; and data science and AI governance support evidence assessment, AI justification, and readiness determination.

The methodological contribution is a formal procedure connecting these foundations to verifiable requirements, population-specific acceptance criteria, and non-compensatory readiness rules, with explicit conditions for reassessment.

# 2. Related Theory and Literature

## 2.1. Existing approaches and unresolved questions

PH decisions concern multiple conditions that shape population health, including digital determinants of health [14]. The EPHFs connect these concerns to organizational responsibilities [2]. A readiness assessment must then establish what information the responsible decision maker needs, for which populations and within what operating window.

Mission engineering decomposes a mission into activities, actors, and systems while maintaining traceability from objectives to architecture and analysis [15,16]. Requirements engineering provides complementary processes for specifying and managing requirements [17]. Healthcare applications of digital engineering remain comparatively underrepresented [18], while its adaptation to healthcare system digital mission engineering is emerging [19]. Public health presents a distinctive information problem: its population includes people who never present for care, authority may derive from statutory duties, and relevant determinants extend beyond the health sector. PH-DME adapts these engineering principles to derive decision-specific information and data requirements from public health objectives and responsibilities.

The front end of the derivation follows two established health informatics practices. ISO 5477, for public health emergency preparedness and response information systems, defines essential elements of information as the information necessary for effective planning, response and coordination, and notes that they are normally defined during preparedness, before an emergency requires them [13]. PH-DME adopts the term and the sequencing: the EEIs of a decision are specified before any data source or AI-enabled contribution is compared. The standard defines the term for emergency preparedness and response, although its examples include routine situational awareness; applying it to routine PH decisions is a transfer that the standard does not test. PH-DME does not adopt the standard’s critical information requirements, which trigger immediate action, because its recorded triggers prompt reassessment of a finding. Scenario-based design derives information needs from practitioners’ work and expresses them as scenarios of use that practitioners can check, and it has been applied to routine and emergency public health operations [20].

The FAIR principles support reuse through persistent identifiers, rich metadata, interoperability and provenance [21]. Yet data can be reusable while still lacking the population coverage, measures or timing required for an intended action. FAIR alone therefore does not establish whether the evidence is sufficient for that decision.

Fitness for use asks whether data are adequate for a defined purpose, a contextual view already established in data-quality standards and research [22,23]. Readiness is the determination reached by applying assessment rules to the applicable data, evidence and conditions of use. PH-DME builds on that contextual view by specifying how requirements and acceptance levels follow from an accountable PH decision and how the findings combine into an outcome.

Douthit et al. treat readiness as specific to an application, arising from the intersection of quality, availability, interoperability and provenance and changing over time [24]. Kothari et al. describe PH emergency-response readiness through collection, storage, preparation, analysis and learning, supported by governance and workforce capabilities [25]. In the PH-DME assessment, the decision, affected populations and operating window form part of the readiness claim itself. Data properties supply evidence against the requirements derived from the mission.

AI governance also asks whether a system should be developed or deployed. The NIST AI Risk Management Framework considers viable non-AI alternatives and supports decisions not to proceed [26]. In PH-DME, the assessor first derives the information requirement and then compares capabilities against common decision criteria. This order reduces the opportunity to shape the need around a preferred technology, although a dated record alone cannot establish that the need was independently derived.

Equity frameworks identify stratifiers and indicators and address the difficulties of sharing evidence across sectors [27]. Governance, provenance and required subpopulations also feature in purpose-specific suitability frameworks [28,29]. Equity assessment is established in AI adoption [30] and model-performance evaluation [31]. PH dataset evaluation considers representation, inclusion and subgroup granularity [32]. PH-DME carries this concern for affected groups into the readiness finding by assessing whether the required decision evidence exists for each group.

Critical systems thinking recognizes that problem framing reflects value judgments about purposes, knowledge, authority, and affected stakeholders [33,34]. Jackson and Keys [35] emphasize the relevance of different methodologies to different problem contexts. Midgley [36,37] integrates boundary critique and methodological pluralism within systemic intervention, addressing marginalization while drawing on complementary methods to support purposeful action.

In public health, information boundaries can conceal unmet population needs. Midgley [36] illustrates how organizational priorities excluded certain needs of older people from recorded assessments, potentially producing misleading aggregate findings.

PH-DME adapts these principles by examining decision and population boundaries and translating the resulting commitments into information requirements, necessity arguments, and acceptance criteria. Missing evidence cannot justify population exclusion, and favorable findings cannot compensate for necessary group-specific failures. Boundary judgments remain open to reasoned challenge and revision.

This selective integration connects critical reflection with requirements engineering and evidence assessment. It does not constitute a full implementation of critical systems heuristics or establish stakeholder participation and legitimacy.

## 2.2. Comparison with closely related frameworks

Table 3 compares four closely related frameworks through their existing provisions, the assessment rules specified by PH-DME and the consequences of those rules. Table S1 retains the broader comparison with mission engineering, AI risk management, data quality, national AI readiness and health-equity monitoring.

**Table 3. PH-DME assessment rules in relation to closely related frameworks.**

| Closest construct | Existing provision | PH-DME rule and its consequence |
| --- | --- | --- |
| Application-specific readiness: Douthit et al. [24] | Readiness depends on the application-specific intersection of quality, availability, interoperability and provenance. | Bind each finding to an accountable decision, named populations, operating conditions and window, with criteria and reassessment triggers. A finding for one use or window cannot be carried into a changed decision without reassessment. |
| Clinical data suitability: Shang et al. [28] | Assess policy and governance, relevance, metadata and provenance, usability and quality, including availability of required subpopulations. | Derive necessary requirements from the decision and distinguish unmet criteria from criteria that cannot be evaluated. A failed criterion and a criterion that cannot be evaluated remain different findings with different remedies; both prevent readiness when the requirement is necessary. |
| Public-health data evaluation: El Burai Felix et al. [32] | Begin with stakeholders and objectives; evaluate nine constructs including representation, inclusion and subgroup granularity. Optional summaries include weighted scores. | Assess necessary requirements separately and prohibit offsetting across them or across applicable named groups. A favorable overall assessment cannot offset failure of a necessary subgroup requirement. The deficit must affect the readiness outcome. |
| Dataset equity: STANDING Together [38] | Identify contextualized groups in advance; justify intended-use suitability; report group-specific limitations and performance; plan monitoring and mitigation. | Retain each in-scope group in the assessment and require evidence that criteria are met before assigning conditional sufficiency. Disclosure of a limitation or a proposed remedy does not establish sufficiency; absent evidence remains visible in the group finding and overall outcome. |

The final column shows what follows from the PH-DME rules. It does not establish that earlier approaches would be unable to reach the same conclusions.

The assessment can draw on established methods. ISO/IEC 5259-2 connects quality measures and acceptance criteria to a defined data usage scope [39]; Data Readiness Levels distinguish access and representation from task-specific utility [10]. In the medical-device regulatory context, FDA guidance assesses real-world data through relevance and reliability and recommends finalizing protocols and analysis plans before reviewing study outcomes [40]. Kahn et al. organize quality assessment around conformance, completeness and plausibility, using internal expectations or external references as appropriate [41]. Such methods can supply evidence for the profile derived from the accountable decision.

HEAAL assesses health equity at eight decision points in AI adoption, including comparison with simpler models [30]. HEAL evaluates equity in model performance against existing health disparities, including intersections [31]. Such model-performance evidence can inform an applicable PH-DME requirement, but the decision data still need assessment, whether or not an AI-enabled contribution is justified. Data Readiness Reports document quality findings, remedies, lineage and usage restrictions [42]. These records provide evidence to assess against the decision-specific criteria.

## 2.3. Research questions (RQ) and scope

**RQ1.** How can a public health and equity objective, informed by critical examination of decision and population boundaries, be translated through a function, process, and accountable decision into traceable information and data requirements?

**RQ2.** When is an AI-enabled contribution justified against feasible alternatives, and how is that judgment separated from readiness?

**RQ3.** How should acceptance criteria and evidence be combined into a decision-specific readiness outcome?

**RQ4.** How can public health data-readiness assessment identify potentially overlooked populations, address population-specific evidence gaps, and establish sufficiency for affected populations rather than infer it from aggregate measures?

These questions are addressed using the decision-specific definition of PH data readiness in Box 1.

**BOX 1.** Public health data readiness

Public health data readiness is the sufficiency of specified data and evidence to support an accountable PH decision and its intended action, for the populations that decision affects, under stated operating conditions and within a defined operating window.

A readiness claim identifies the decision and its owner, the supporting data and evidence, affected populations, operating conditions and window. The finding must be reassessed when a recorded trigger is met. Readiness does not constitute authorization to act.

The framework develops and demonstrates a decision procedure; it supplies neither universal thresholds nor evidence of intervention effectiveness. Readiness determination does not, by itself, establish legal compliance or AI-system safety.

# 3. Materials and Methods

## 3.1. Study design and source identification

The study combines conceptual framework development with formative evaluation, informed by an integrative, standards-informed literature review using purposive source selection. The review supports framework construction and requirements derivation rather than exhaustive literature mapping.

Sources were identified through examination of international standards and authoritative guidance, targeted literature searches, citation chaining and authors’ domain knowledge. Identification was iterative, addressing emerging conceptual and requirements-development gaps. Selection considered relevance to PH-DME, contribution to requirements derivation, scientific or normative authority, and accessibility, with preference given to original publications and authoritative specifications.

The original catalog-development corpus comprises 95 documents: 37 normative instruments and 58 research or practitioner publications, with a source-identification cutoff of September 30, 2026.

Source analysis involved extraction of relevant propositions, formulation and consolidation of candidate requirements, assignment of provenance classifications, and documentation of supporting evidence. Source accessibility, passage locators, support relationships, verification status, and candidate-resolution records are documented in Tables S2 and S5.

The catalog-development corpus is distinguished from literature informing the framework’s theoretical and methodological foundations. After the original catalog was constructed, boundary critique was integrated into the ten-step derivation and demonstrations without retrospectively altering the original corpus or requirements catalog.

Formative evaluation comprises a documentary source screen and a constructed end-to-end assessment.

## 3.2. Requirements derivation and catalog construction

Candidate requirements were developed from extracted source propositions and identified design needs. Source type, passage-verification status, source–requirement support relationship, and complete-requirement provenance were recorded separately. Provenance was classified as directly traceable, synthesized across sources, or introduced to address an identified gap. Verification of a supporting passage does not establish support for the complete requirement.

The derivation records document supporting premises, synthesis rationales, dependencies, exclusions, and reassignments (Tables S2, S5, and S6). Requirements were classified by origin of obligation: foundational data and information requirements (Class A), AI lifecycle requirements (Class B), and public health mission requirements (Class C). Class B applies only to a justified and specified AI-enabled contribution.

Twenty-four data-quality characteristics were organized into eight author-defined categories: accuracy, completeness, timeliness, consistency, accessibility, integrity, relevance, and security. Their correspondence with ISO/IEC 25012 [22] was examined through a documented crosswalk (Table S3).

Eight information conditions were separately derived through decision decomposition and cross-checked against the 12 essential public health functions (Table S4). Information conditions specify what must be known; data-quality categories describe properties of the supporting data. Neither classification is claimed to be exhaustive.

The resulting catalog contains 68 candidate requirements with defined applicability and provenance. Decision-specific profiles translate necessary obligations into evaluable acceptance criteria. Composite requirements must satisfy every applicable component. Four separate conditions govern AI justification and contribution readiness.

The catalog excludes model performance and organizational capacity as independent assessment domains while retaining their relevant data-related obligations. Internal consistency checks were conducted; independent catalog validation remains outstanding.

### 3.3. Equity specification and formative evaluation

Boundary critique informs the examination of decision purposes, affected populations, justified exclusions, and the knowledge required for assessment. Population-specific criteria address named groups and relevant intersections. Missing evidence does not justify removing an affected population from the assessment.

Formative evaluation examines requirements traceability, profile coverage, evidence classification, determination logic, and sensitivity to population assessment boundaries. Internal computational checks examined 9,472 combinations of assigned requirement findings and AI gate results and reproduced the constructed assessment counts and allocation calculations (Supplement S12).

The documentary source screen evaluates properties identifiable from published documentation without estimating unsupported operational quantities. The constructed case specifies a decision, assessment profile, and illustrative evidence to examine group-specific findings, alternative assessment boundaries, and the effects of evidence updates. Constructed values are not observations from operational public health practice.

The demonstrations do not establish operational effectiveness, comparative superiority, or the legitimacy of population boundaries through stakeholder participation.

## 4. Results

### 4.1. Coverage boundaries in existing instruments

The authors’ crosswalk identifies full correspondence for three categories, partial correspondence for four, and no separately named counterpart for relevance (Table S3). This describes correspondence between the selected categories and ISO/IEC 25012, not the standard’s adequacy for every use. Coverage and representation also require a population reference, while timeliness and relevance depend on the intended decision [32].

### 4.2. The mission-to-decision derivation

PH-DME specifies ten steps: (1) population health and equity objective; (2) essential PH function; (3) operational process; (4) accountable decision; (5) information requirements, expressed as EEIs; (6) consideration of an AI-enabled contribution; (7) verifiable readiness requirements; (8) acceptance criteria; (9) assurance evidence; and (10) readiness determination. Figure 2 presents Steps 1–7 with the cardiovascular example. Sections 4.6–4.7 specify the assessment sequence; Section 4.8 presents a documentary source screen and a complete constructed case.

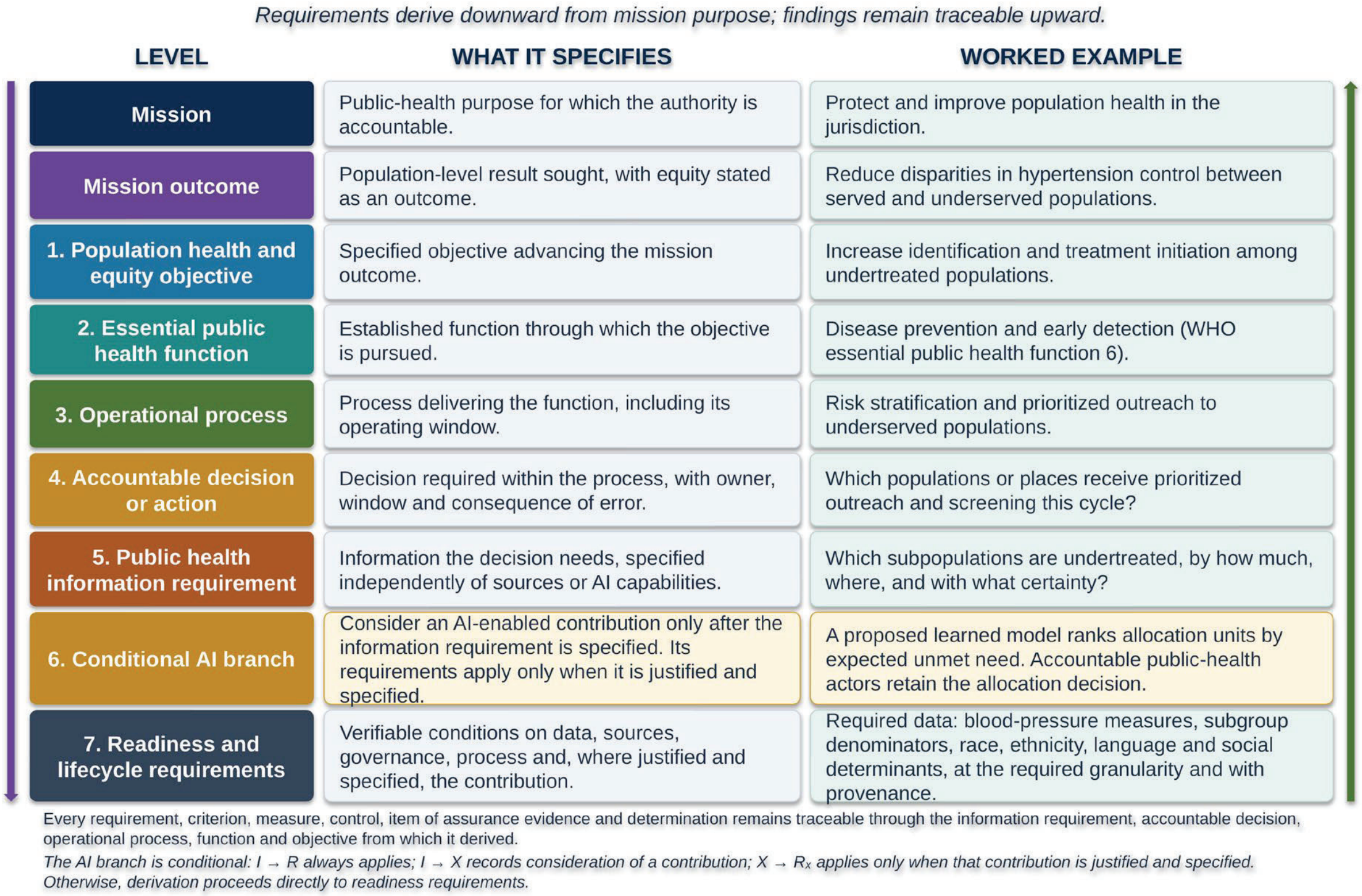

*Requirements derive downward from mission purpose; findings remain traceable upward.*

| LEVEL | WHAT IT SPECIFIES | WORKED EXAMPLE |
| --- | --- | --- |
| **Mission** | Public-health purpose for which the authority is accountable. | Protect and improve population health in the jurisdiction. |
| **Mission outcome** | Population-level result sought, with equity stated as an outcome. | Reduce disparities in hypertension control between served and underserved populations. |
| **1. Population health and equity objective** | Specified objective advancing the mission outcome. | Increase identification and treatment initiation among undertreated populations. |
| **2. Essential public health function** | Established function through which the objective is pursued. | Disease prevention and early detection (WHO essential public health function 6). |
| **3. Operational process** | Process delivering the function, including its operating window. | Risk stratification and prioritized outreach to underserved populations. |
| **4. Accountable decision or action** | Decision required within the process, with owner, window and consequence of error. | Which populations or places receive prioritized outreach and screening this cycle? |
| **5. Public health information requirement** | Information the decision needs, specified independently of sources or AI capabilities. | Which subpopulations are undertreated, by how much, where, and with what certainty? |
| **6. Conditional AI branch** | Consider an AI-enabled contribution only after the information requirement is specified. Its requirements apply only when it is justified and specified. | A proposed learned model ranks allocation units by expected unmet need. Accountable public-health actors retain the allocation decision. |
| **7. Readiness and lifecycle requirements** | Verifiable conditions on data, sources, governance, process and, where justified and specified, the contribution. | Required data: blood-pressure measures, subgroup denominators, race, ethnicity, language and social determinants, at the required granularity and with provenance. |

Every requirement, criterion, measure, control, item of assurance evidence and determination remains traceable through the information requirement, accountable decision, operational process, function and objective from which it derived.

*The AI branch is conditional: $I \rightarrow R$ always applies; $I \rightarrow X$ records consideration of a contribution; $X \rightarrow R_x$ applies only when that contribution is justified and specified. Otherwise, derivation proceeds directly to readiness requirements.*

**Figure 2. Mission-to-decision traceability for deriving public health data readiness requirements.**

*Note. Requirements are derived downward from the objective through the function, process, decision and information requirement. Each finding remains traceable upward to that requirement. Mission and mission outcome supply the strategic context; the numbered objective begins the derivation. AI is considered at Step 6 and contribution-specific requirements apply only when it is justified and specified.*

The first five steps establish what the decision maker needs to know. The objective identifies the intended outcome and populations; the function identifies the capacity engaged; and the process identifies the activity and its window. For the accountable decision, the record identifies the owner and the consequence of error.

The intended action is what the decision directs, while the intended use is how data and evidence inform it. In the example, the action is to allocate prevention capacity; data are used to estimate and compare unmet preventive-service need.

Drawing on Ulrich’s critical systems heuristics [33], PH-DME applies twelve adapted boundary-critique questions across the ten-step derivation, addressing motivation, control, knowledge, and legitimacy (Table S7C). The questions examine current and proposed purposes, authority, operational constraints, knowledge needs, affected populations, and representation. Alternative boundaries and potentially overlooked populations are considered explicitly. The resulting judgments inform decision scope, information requirements, AI justification, necessity arguments, and acceptance criteria. Material concerns are resolved through documented review; accepted changes generate a new profile version. Existing data availability does not determine which populations or information requirements should be included.

AI is considered once the EEIs have been stated. Assessment of the decision data continues if no contribution is justified or if the available evidence leaves it under consideration. A justified and specified contribution adds its requirements to the profile at Step 7.

Requirements specify what the data must contain, at what coverage and resolution, and under what source and use conditions. Acceptance criteria set the required level before evidence review. Evidence supports a requirement-level determination, and the specified rules combine those findings into the outcome.

A requirement enters the profile only if it serves an EEI. Its necessity argument explains which intended claim or action would become unsupported if it were unmet, and why the resulting consequence or error would be unacceptable. The profile must also cover every EEI and named population domain with an applicable assessment. The approving role records this coverage before evidence review.

## 4.3. Conditions for AI-enabled contribution

An AI-enabled contribution faces two separate judgments. At Step 6, two conditions determine whether it is justified. At Step 10, two further conditions determine whether a justified and specified contribution may proceed. Table 4 states all four derivation conditions.

**Table 4. The four derivation conditions for an AI-enabled contribution, and the effect of evidence that does not settle them.**

| Condition | Step | Required evidence | Effect of failure or unresolved evidence |
| --- | --- | --- | --- |
| Antecedence | 6 | A dated, versioned derivation of the information requirement before capability comparison. Retrospective records are labeled as reconstructed. | Failure: not justified. Unresolved: under consideration. Class B is not activated. |
| Comparative justification | 6 | Material decision-relevant benefit against feasible AI and non-AI alternatives for the same decision target, population, window and acceptance criteria. Record data and resource differences, uncertainty, risk, cost and burden. | Failure: not justified. Unresolved: under consideration. |
| Deliverability | 10 | The data, authority, resources and controls can be obtained and used within the decision window. | Failure or inability to evaluate: not ready to proceed. |
| Data-fitness non-degradation | 10 | Against the approved pre-contribution baseline, the contribution preserves every named group’s satisfaction of necessary data criteria. Record changed collection or replacement of observed values; quantitative changes are assessed against those criteria. | Failure or inability to evaluate: not ready to proceed. Model fairness and safety remain separate. |

At Step 6, failure of either condition yields not justified under this procedure; unresolved evidence leaves the contribution under consideration. A failure of the antecedence condition establishes a procedural defect, not that the technology is inferior. At Step 10, contribution readiness is blocked if a gate fails or cannot be evaluated. Assessment of the decision data continues independently.

The framework requires an AI-enabled contribution to show a material benefit for the decision when compared with feasible alternatives on common terms, including risk, cost, uncertainty and operational burden. A non-AI alternative can remain viable, but an asserted advantage or one unrelated to the EEIs is insufficient. Comparison with simpler models is established in equity assessment [30]; PH-DME makes that comparison binding on the justification finding.

Justification establishes the case for a contribution of the specified kind. Selection among particular designs remains a specification question governed by the applicable Class B requirements and recorded alternatives.

A proposed contribution carries one of four justification states: not considered, under consideration, justified, or not justified. A not-justified result is recorded with its reason; the decision is then assessed without that contribution. Antecedence and comparative justification make the stated sequence and comparison inspectable, but do not establish that the information requirements were independent of a preferred solution.

## 4.4. Readiness requirements

The eight information conditions specify what must be known for the decision; the eight quality categories specify properties the data must exhibit. The information conditions are derived from the mission and decision, while the quality categories organize properties drawn from the standards.

Aggregate completeness can conceal inadequate evidence for a smaller group. Differential missingness concerns the pattern of absence, while representativeness must be judged against a population reference. A record-level missingness check may not reveal that a required stratifier is absent. These are distinct questions, each needing a criterion at the resolution of the information requirement.

## 4.5. Requirements catalog

Table S6 contains 25 Class A, 23 Class B and 20 Class C requirements. Class A covers foundational data conditions. Class B applies across the lifecycle of a justified and specified contribution. Class C concerns the mission, jurisdiction, population and decision. Requirements are mapped to the quality categories where appropriate; a separate value identifies governance, stewardship and operational obligations. Only requirements necessary for the specified use enter its applicable profile.

The revised catalog labels no requirement as directly traceable, 61 as syntheses and seven as identified gaps. These provenance labels describe candidate obligations, not independently validated requirements. Every requirement has at least one checked, non-pending supporting evidence record, but verification of constituent premises does not establish the validity of the complete obligation.

Direct support requires an equivalent obligation in the source. Synthesis requires an explicit account of how source propositions have been assembled, while a gap designation identifies an author-proposed obligation addressing a design need for which equivalent support was not identified in the examined material. Table S6B retains the mappings and verification limits. Where support for the complete statement remains unconfirmed, the requirement is treated as an author-proposed obligation, and its use must be justified by the decision.

## 4.6. Acceptance criteria, evidence and the readiness determination

Acceptance criteria state the level a requirement must meet for the specified use. For each necessary requirement and assessment domain, the S7 record identifies the criterion, evidence, determination, accountable role and reassessment trigger. The criterion also states how uncertainty will be handled. When an interval crosses a threshold, the approved rule governs the finding; the crossing alone does not make the criterion unevaluable. If the profile lacks a required uncertainty rule, it remains incomplete and pending until the rule is approved; missing specifications are not evidence findings.

A requirement that refers to groups is assessed for each relevant named group or intersection; other requirements are assessed overall. Missing evidence cannot remove a group from scope. Each evidence field identifies a source or states what was sought, for whom, at what resolution and what was unavailable. Shared evidence may be referenced once, but every named group retains its own criterion and determination. A screen organized by dimension cannot replace these group records.

Criteria are approved before evidence review. A conditional finding means the evidence shows that the criterion is currently met within specified constraints. Each constraint has a responsible role and a stated duration. It must remain enforceable throughout the decision window and any required follow-up period. Neither a planned remedy nor a statement of a limitation establishes sufficiency. Before combining the findings, the assessor checks whether all retained conditions can be fulfilled together in one operating arrangement. If they are demonstrably incompatible, the affected findings are insufficient; if compatibility remains unresolved, they are not evaluable. Separate access or use arrangements may resolve a conflict, in which case the conditions can be reassessed.

Suppressing small cells protects individuals and at the same time removes the evidence a group-referring criterion needs. PH-DME does not resolve that tension by preferring one over the other. The suppression rule is stated in advance, its effect on the visibility of named groups is recorded, and that effect is carried into the determination rather than discovered afterwards. Where suppression prevents evaluation of the criterion and no admissible alternative evidence settles it, the in-scope domain receives a not-evaluable determination rather than being excluded from the profile. Table 5 defines the four requirement-level determination values and distinguishes them from “not applicable,” a prospective applicability decision rather than an assessment result.

**Table 5. Determination values and applicability.**

| Value | Meaning and effect |
| --- | --- |
| Sufficient | The criterion was evaluable and the evidence met it. |
| Sufficient with conditions | The evaluable criterion is met under specified, evidenced constraints. Conditions are owned, time-bounded and jointly feasible for the assessed operating arrangement; planned remediation alone is insufficient. |
| Insufficient | The criterion was evaluable and the evidence did not meet it. Adverse; calls for work on the data, the operating arrangement or the decision. |
| Not evaluable | The criterion could not be assessed at the resolution the objective requires. Adverse; calls for work on the evidence, its resolution or the means of obtaining it. |

| Value | Meaning and effect |
| --- | --- |
| Not applicable | An applicability decision taken before criteria are set, with a recorded rationale. Not a determination and not available as an outcome of evidence review. |

Apply the precedence rule across all applicable necessary requirements and domains: any insufficient finding makes data readiness insufficient; otherwise, any not-evaluable finding makes it not evaluable; otherwise, any conditional finding makes it sufficient with conditions; otherwise it is sufficient. A satisfactory result cannot offset an adverse result for another necessary requirement or named group.

Insufficient and not evaluable imply different remedies. Evidence that a required attribute is absent establishes failure of a presence criterion. When an absent stratifier prevents computation of a quantity required by another criterion, that criterion cannot be evaluated. Reason codes distinguish criterion failure, missing or inadequately attributable evidence, and an unmet authority or stewardship condition. They do not add new determination values.

An AI-enabled contribution may be justified and specified while still not ready to proceed. Its readiness depends on the applicable Class B requirements and the two Step 10 gates and is recorded separately from data readiness. Table 6 combines these branches. If a contribution is absent, under consideration, not justified or not yet specified, the outcome concerns the decision without it and provides no permission to use it.

**Table 6. Decision rules for combining data readiness and contribution readiness.**

| Rule order | Data readiness | Contribution status/readiness | Overall readiness outcome |
| --- | --- | --- | --- |
| 1 | Insufficient or not evaluable | Any status or readiness result | Not ready to proceed |
| 2 | Sufficient or sufficient with conditions | No justified and specified contribution is included in the decision being assessed | Follows data readiness: sufficient → ready to proceed; sufficient with conditions → ready to proceed with conditions |
| 3 | Sufficient or sufficient with conditions | Justified and specified contribution: not ready to proceed | Not ready to proceed |
| 4 | Sufficient or sufficient with conditions | Justified and specified contribution: ready to proceed or ready to proceed with conditions, with at least one conditional result across the two readiness branches | Ready to proceed with conditions |
| 5 | Sufficient | Justified and specified contribution: ready to proceed | Ready to proceed |

Before combining the branches, the assessor checks profile coverage and whether the retained conditions can be fulfilled together. An adverse finding on either applicable branch yields not ready to proceed. Otherwise, any conditional result yields ready to proceed with conditions; if all findings are sufficient without conditions, the outcome is ready to proceed. All conditions remain attached to the findings. Authorization remains separate.

The substantive judgment concerns which requirements are necessary and what would satisfy them. Each necessary requirement must be traced to an EEI and a consequence of failure; desirable but unnecessary properties are excluded with reasons. The record for each criterion states the tolerated consequence, the assumptions linking a data limitation to that consequence, and the approver. Prospective records make these judgments open to scrutiny, but do not establish their adequacy. Section 4.9 governs challenges and changes.

## 4.7. Formal representation

The formal representation allows the completeness of a record to be checked separately from the merits of its findings. Table 7 identifies the objects needed to reconstruct a decision and its assessment. Symbols denote formal objects; Class A, Class B and Class C denote requirement classes and are unrelated to those symbols.

The boundary-review object $B(d,v)$ documents the question examined, current and alternative framings, supporting rationale, potential consequences, affected profile objects, accountable reviewing role, and disposition. Each record is linked to the decision $d$ and profile version $v$. Boundary-review dispositions are retained, revised, pending, or not applicable; they are administrative statuses rather than readiness determination values. A complete profile requires documented boundary examination and resolution of material challenges. Findings and decision-level outcomes remain attributable to the approved profile version. Formally, $B(d,v) = \{b_1, \ldots, b_n\}$, with each $b_j = (\kappa_j, \varphi_j, \alpha_j, \rho_j, \chi_j, \lambda_j, \omega_j, \sigma_j)$, representing the question, current framing, alternative framing, rationale, consequences, links to profile objects, reviewing role, and disposition (Table S7D).

**Table 7. Formal objects and their roles in the PH-DME derivation.**

| Object | Content | Assessment role |
| --- | --- | --- |
| O, F, P | Objective, essential function and operational process | Identify the PH outcome, populations, activity and operating window. |
| D, I | Accountable decision and information requirements | Specify the intended action, owner, consequence of error and what must be known. |
| A | Accountable roles | Identify who owns the decision, evaluates evidence and implements conditions. |
| S, G, N | Dimensions, named groups and intersections | Define the population domains relevant to each group-referring requirement. |
| X | AI-enabled contribution record | Record proposed contribution, justification status, evidence, specification and lifecycle stage. |
| R | Applicable requirements | Record class, necessity and trace to the EEI; check coverage of every EEI and domain. $R_X$ identifies contribution-specific requirements. |
| C | Acceptance criteria | Record measure, required level, domain, rationale and approval before evidence review. |
| E | Evidence or evidence-absence record | Identify source and period, or what was sought at the required resolution and remained unavailable. |
| Q | Requirement-level determinations | Assign a value to every applicable requirement and domain; retain reasons, conditions, owner and trigger, with condition compatibility checked. |
| $\Delta$ | Decision-level readiness record | Record data readiness, any applicable contribution readiness and the overall rule-derived outcome; keep authorization separate. |
| B | Boundary-review and challenge records | Document alternative framings, potentially overlooked populations, knowledge limitations, rationales, accountable review, and dispositions; link material changes to affected profile objects. |

The derivation is

$$O \rightarrow F \rightarrow P \rightarrow D \rightarrow I \ (1),$$

followed by requirements, criteria, evidence, determinations and outcome:

$$I \rightarrow R \rightarrow C \rightarrow E \rightarrow Q \rightarrow \Delta \ (2).$$

A proposed contribution adds $I \rightarrow X$; once justified and specified, it activates $RX \subseteq R$. Closing that branch does not remove the requirements needed for the decision data.

For a requirement r that refers to groups, the assessment domains Ur are the named groups within the relevant dimensions, together with intersections specified in advance. For other requirements, Ur contains the overall decision scope. Dimensions organize the groups; an assessment of a dimension is not itself a group-level record.

An intersection is specified when required by the objective, a legal duty or a plausible mechanism of differential risk. The assessment need not include every possible combination, but the selected domains and criteria must be explicit. Exclusions require a rationale recorded in advance; missing evidence cannot remove an in-scope group. A dimension-level source screen can establish whether group assessment is possible but cannot supply the determinations for named groups.

Each applicable requirement, domain, decision, operating window and approved profile version has one determination $q(r,u,d,t,v)$ drawn from the four values in Table 5. The decision record $\Delta(d,t,v)$ contains data readiness, contribution readiness where applicable and the rule-derived overall outcome.

The operating window index limits the period covered by the finding. Reassessment is required earlier if the decision, affected populations, data currency, definitions, source or transformations, operating conditions or authority for use change. These triggers connect the assessment to the governance described in Section 4.9.

*A complete application must meet three structural conditions:*

**1.** Every EEI and named population domain is covered by an applicable requirement and criterion. Every admitted requirement traces back to the decision, process, function and objective, with its necessity justified. Contribution-specific requirements also trace to the contribution that activates them.

**2.** For each combination of requirement, assessment domain, decision, operating window and profile version, the record contains one approved criterion, evidence or a structured evidence-absence record, and one determination. All conditions refer to a jointly feasible operating arrangement.

**3.** Every exclusion has a reasoned disposition. One accountable role owns the decision; all applicable findings enter the outcome. An incomplete assessment profile remains pending and receives no decision-level readiness outcome. Completed requirement-level findings or source-screening observations do not substitute for assessment of missing EEIs or domains. A complete profile containing unevaluable criteria follows the non-compensatory determination rules.

**Algorithm 2. Public health data-readiness determination**.

**Input:** approved assessment profile, boundary-review records, evidence and AI contribution record, where applicable.

1. If the profile is incomplete or unapproved, or a material challenge remains unresolved, return pending without a decision-level readiness outcome.
2. Assess every applicable necessary Class A/C requirement and domain against its approved criterion. Record S (sufficient), C (sufficient with conditions), I (insufficient), or N (not evaluable). Document non-applicability separately.
3. If an AI contribution is justified and specified, assess applicable Class B requirements and both Step 10 gates. Otherwise, do not activate the contribution branch.
4. Evaluate joint feasibility of retained conditions across all applicable branches. Assign I to affected findings for demonstrated incompatibility or N for unresolved compatibility, preserving established failures. Recheck affected gate results; repeat compatibility review if gate reassessment changes the retained conditions.
5. Aggregate Class A/C findings by $I > N > C > S$. For an active contribution, any Class B finding of I or N, or failed or unevaluable gate, blocks contribution readiness; otherwise, retain applicable conditions and determine readiness with conditions or readiness, as appropriate.
6. Combine branches according to Table 6. Record findings, blocking reasons, conditions, accountable roles, operating window, profile version and reassessment triggers.

**Output:** data readiness, contribution readiness where applicable, and overall readiness outcome. Action authorization remains separate.

## 4.8. Applied demonstration

Consider a health department deciding where to allocate outreach and screening capacity in its next program cycle. In this constructed scenario, the objective is to reduce cardiovascular disparities, and the program lead must identify the communities that will receive intensified prevention. The lead needs to compare unmet preventive-service need at the allocation unit and establish how the program will evaluate whether the allocation reduces that shortfall. Disease prevalence alone establishes neither service shortfall nor program effect. An operational assessment would therefore define the need and service measures, their denominators and the periods they cover.

The candidate data package combines published small-area disease estimates, local service records, area-level determinant indicators and vital statistics. We screen only the first source, using CDC PLACES documentation to establish whether its documented properties would permit later assessment of the affected groups. No extract from a particular release is assessed. The constructed objective and equity guidance define the dimensions covered by the screen: race and ethnicity, age, sex, area-level socioeconomic position and geography.

The department is considering a learned model that would rank allocation units by expected unmet need. We reconstruct the derivation with information requirements stated before capabilities are compared. Alternatives are compared against the same target, data, operating window and decision criteria. In the constructed scenario, local linkage and descriptive analysis lack population denominators, direct small-area estimation lacks adequate sampling, and survey augmentation cannot be completed within the decision window. Rule-based area prioritization remains feasible, but ranks a proxy rather than estimated unmet need. These limitations are assumptions of the scenario, not findings about an actual department.

Model-based small-area estimation is also considered. The paper treats it as a contribution learned from data and therefore subjects it to the associated assurance obligations. This is a choice about the scope of assurance, rather than a claim that every such statistical method is conventionally classified as AI or that the chosen scope is identical to the OECD definition [43]. Neither this classification nor the limitations of the alternatives establish a material benefit from the proposed ranking model. The proposed ranking model consequently remains under consideration. It has not been justified or specified, so Class B requirements and the assessment of contribution readiness are not activated.

CDC PLACES produces prevalence estimates through multilevel regression and poststratification [44]. Although these estimates are external model outputs, their use in the decision is assessed under Classes A/C. Through A02, A04, C05 and the relevant criteria for the intended use, the consumer records how the estimates were produced, the model or release version, the evidence on uncertainty and the limits on use. This preserves the evidential content of B23 without activating the supplier’s full Class B lifecycle profile. If the supplier evidence is missing, the affected criterion retains that gap.

The source does not break down each measure by demographic subgroup, and CDC cautions against inferring local trends or program effects from the estimates alone [45]. These limitations were known to the authors before the formal screen, so the screen cannot establish that the criteria were chosen independently of the evidence.

The screen addresses 12 of the 45 Class A/C catalog entries; the other 33 remain unassessed, not excluded as inapplicable. Of the 12 screened entries, 11 are applicable: two are assessed overall and nine potentially refer to groups. Across the dimensions, four requirement–dimension combinations and one whole entry are inapplicable. This yields 43 observations and five non-applicability records. Table 8 summarizes the observations. None is aggregated into a named-group or whole-decision outcome. Table S8 retains the evidence and reasons.

**Table 8. Documentary source-screening observations by assessment dimension.**

| Assessment dimension | Sufficient | With conditions | Insufficient | Not evaluable | Total |
|---|---|---|---|---|---|
| Overall | 0 | 0 | 0 | 2 | 2 |
| Race and ethnicity | 0 | 0 | 2 | 6 | 8 |
| Age group | 0 | 0 | 2 | 6 | 8 |
| Sex | 0 | 0 | 2 | 6 | 8 |
| Area-level socioeconomic position | 0 | 0 | 1 | 7 | 8 |
| Geographic area | 2 | 0 | 1 | 6 | 9 |
| Total | 2 | 0 | 8 | 33 | 43 |

*Note. Source-screening observations establish whether a later group-level assessment may be feasible; they are not determinations for named groups. Geographic relevance is assessed once rather than repeated across the four equity dimensions; emergency continuity is inapplicable to this routine cycle. Class B remains inactive. The observations reuse documentary findings and are not independent evidence.*

The source can describe geographic differences more readily than differences between population subgroups. For each person-level dimension, the source-property criteria for C03 and C17 fail. Without the required stratification, C08, C09 and C10 cannot be evaluated. Area-level socioeconomic grouping would require a linkage that has not been assessed, leaving C03 unevaluable for that dimension.

Other gaps concern the evidence needed to judge suitability. Denominator provenance and publication thresholds alone do not establish denominator adequacy or residual disclosure risk, so C01 and C14 remain unevaluable. The geographic C08 record also lacks its required adequacy assessment. C20 cannot be evaluated in any dimension because the screen supplies no mapping from applicable equity instruments to the indicators they require for this use. No selected source period or release-specific lineage has been assessed, leaving A01 and A04 unevaluable.

A remedy must address the reason for the adverse finding. Adding demographic labels, for example, does not create valid subgroup burden estimates; these require suitable outcome evidence or a separately justified estimator. Linking another source changes the whole data package. The assessment must therefore revisit source purpose (A01), applicable sharing conditions (A23), authority (C13), provenance and disclosure risk (C14), alongside data fitness. A linkage may improve group coverage while introducing a disclosure or authority failure; better coverage cannot offset that failure.

Table 9 shows why omission matters when a fixed allocation is shared among populations: missing units may divert capacity away from a priority group. The coverage criterion is derived from illustrative tolerances and modeling assumptions, which are made explicit for approval. Separate criteria are still needed for accuracy and precision. The example does not estimate an operational allocation error rate.

**Table 9. Illustrative risk-based criterion and documentary screening results for C03.**

| Field | Entry |
|---|---|
| Requirement and scope | Data support stratified unmet-need estimation for the priority groups named by the objective. This source screen concerns race and ethnicity at the allocation unit. |
| Criterion | Stratified burden estimates for the named groups are available in at least 90% of allocation units. Coverage is measured across units; this does not establish the accuracy of any estimate. This is a prospective operational criterion, not the criterion evaluated in the S8 documentary source screen. S8 checks the antecedent availability of required stratification, not release-specific coverage against the 90% threshold. |
| Risk basis | Let $m$ be the tolerated share of true priority units omitted and $r > 0$ an assumed upper bound on $P(\text{priority} \mid \text{excluded}) / P(\text{priority})$. Required coverage is at least $1 - m/r$. Illustrative $m = 0.20$ and $r = 2$ give 90%. For a top-decile priority set, the worst-case $r = 10$ requires 98%. The 90% choice is therefore conditional on an assumption, not a worst-case guarantee. |
| Assumptions and approval | Group definitions must be reconcilable and service records aggregable to the same units. These matters, the risk tolerance and $r$ require documented justification and approval by the program lead before assessment. |
| Evidence and observation | CDC PLACES FAQs establish that demographic subgroup breakdowns of each measure are not published [45]. Observation: insufficient; reason: the required source property is absent. This is not a determination for any named group. |
| Response and reassessment | Seek valid subgroup outcome evidence or a separately justified estimator, with any linkage authorized and assessed. Additional demographic attributes alone do not remedy |

| Field | Entry |
| --- | --- |
| | failure. Reassess when relevant evidence becomes available; retain the affected groups in scope. |

A second constructed case follows the assessment through to an outcome for named groups, using a complete profile (Table 10). On day 3, a program lead must allocate 100 routine reminder calls for days 3–9 between registered adults aged 18–64 and those aged 65+. The calls concern overdue screening invitations within this closed register; the decision does not assess community-wide need or clinical priority. The allocation rule calculates the older group’s share from the overdue counts and rounds it to the nearest block of five calls. The younger group receives the remainder. Within each group, verified overdue records are contacted in oldest-invitation order.

To support that decision, the profile requires counts for each group and evidence that unknown status cannot change the rounded allocation. It also requires usable records for later comparison of contact and completion, together with the authority and controls needed to use the register. Table S10 records every applicable requirement, excluded catalog entry, criterion and item of constructed evidence.

**Table 10. Complete constructed example: group findings, evidence update and readiness outcome.**

| Assessment component | Initial evidence and finding | Updated evidence and finding |
| --- | --- | --- |
| Decision and profile | Allocation fixed on day 3; 100 calls during days 3–9; both named age groups. Counts, robust allocation, follow-up evaluability and controlled use are necessary. Population definitions and group assignment (C01/C03) are sufficient for both groups. | Evidence updated before the day-3 allocation is fixed; same scope, criteria and rule. Class B remains inactive. |
| Group status coverage (C08) | Younger: 891/900 known, sufficient. Older: 50/100 known, insufficient against the 90% criterion. | Younger unchanged; older 100/100 known. Both sufficient. |
| Differential missingness and allocation (C09) | Younger overdue count 171–180; older 20–70. Older allocation can round to 10–30 calls: insufficient. | Older count fixed at 40. Its calculated share is 18.18–18.96 calls, always rounding to 20: sufficient. |
| Follow-up data (C17) | Linkage test not supplied for either group: not evaluable. | Test records retain group, invitation/contact and completion fields and stable identifiers for both groups: sufficient. |
| Other necessary controls (Table S10) | Constructed evidence satisfies the remaining profile. Restricted access and timed retention are already tested: sufficient with conditions on the affected requirements. | Same controls remain in force; their conditions are jointly compatible with the allocation and follow-up collection. |
| Rule-derived outcome | Insufficient data readiness; not ready to proceed. Pooled coverage and omission of the older group cannot overturn the finding. | Sufficient with conditions; ready to proceed with conditions for 80 younger-group and 20 older-group calls. |
| Owner and reassessment | Program lead retains both groups and commissions the missing evidence. | Lead verifies the controlled workspace before use. Reassess at day 9 or earlier if counts, group scope, definitions, authority or controls change. |

At the outset, completion status is known for 941 of the 1000 registered adults (94.1%), exceeding the illustrative 90% criterion. That overall result conceals a marked difference. Coverage is 891/900 (99%) for adults aged 18–64, but only 50/100 (50%) for adults aged 65+. The pooled check passes while the older-group criterion fails. Moreover, the unknown statuses could change the allocation, and there is no evidence that follow-up records can be linked. The decision is therefore not ready to proceed. Removing the older group would change the approved scope rather than resolve the failure.

In the updated-evidence scenario, the older-group statuses are verified and the follow-up test is supplied before the day-3 allocation is fixed. After verification, the older group has 40 overdue records. The younger group’s possible overdue count remains between 171 and 180. The remaining uncertainty no longer changes the allocation: the older group’s share is $100 \times 40/(40 + y)$, with $y$ from 171 to 180, or 18.18–18.96 calls, which always rounds to 20. The allocation is therefore 80 calls for the younger group and 20 for the older group. All necessary criteria are now met within the already-tested access and retention conditions, yielding ready to proceed with conditions. The facts and policy choices are constructed; they are neither observed program results nor recommended thresholds.

A boundary-sensitivity comparison distinguishes evidence correction from reconsideration of assessment scope. Under unchanged evidence, pooled coverage meets the illustrative criterion, whereas coverage for adults aged 65+ fails.

The boundary-review procedure documents why group-specific assessment is necessary rather than allowing aggregate coverage to determine analytical resolution.

Examining an alternative objective also identifies eligible residents outside the register as a potentially overlooked population. Extending the decision to community-wide outreach would require different population denominators, information on unmet need and access, and reconsideration of operational authority and criteria. The register-based decision remains unchanged; the broader framing requires a separate profile and receives no readiness determination. Illustrative boundary-review records are provided in Table S10E.

## 4.9. Applying the framework

Before evidence review, the decision owner approves the decision scope, boundary-review dispositions, EEIs, population domains, necessity arguments, and acceptance criteria. The assessor verifies profile coverage and records unresolved concerns. A material boundary challenge, including potential population exclusion or an inadequately justified criterion, keeps the assessment pending until resolved.

Challenges record the disputed commitment, supporting rationale, reviewing role, and disposition. Accepted changes generate a new profile version and trigger reassessment of affected records. Earlier findings are retained; scope and criteria cannot be changed merely to remove adverse findings. Approval documents accountability but does not independently establish the ethical legitimacy of the selected boundaries. Escalation does not remove an adverse finding when an authority requirement in a valid profile is unmet or cannot be evaluated.

A conditional finding records the condition, responsible role, evidence of current fulfilment and reassessment trigger. The conditions must also be feasible together (Section 4.6). Local monitoring, source-operator notices and material source changes can trigger reassessment. The record names who detects and reports the event, the affected source version and findings, the reviewer, and the evidence needed before findings can be reissued.

An authority may still have to act when the readiness finding is adverse. Its separate authorization records the responsible role, lawful authority, reasons, anticipated harms of action and delay for affected groups, permitted scope and duration, and review trigger. Accepting the risk does not change the readiness finding. A decision re-specified at a coarser resolution requires a new profile recording the loss of group visibility; it cannot retrospectively repair the earlier finding.

Algorithm 1 (Table S7D) specifies boundary review and assessment-profile preparation, including resolution of material challenges, versioning, and profile completeness checks.

# 5. Discussion

## 5.1. Principal findings

PH-DME connects critically examined mission and decision boundaries to traceable information and data requirements (RQ1), separates AI justification from contribution readiness (RQ2), and specifies how evidence and acceptance criteria combine into decision-specific outcomes (RQ3). Population boundary examination and group-specific assessment address potential exclusions and prevent favorable aggregate findings from compensating for necessary group-specific failures (RQ4).

The documentary screen identifies source limitations relevant to subsequent population-specific assessment. The constructed case demonstrates evidence correction within a fixed profile and sensitivity to alternative analytical and decision boundaries. These are procedural findings rather than evidence of operational effectiveness.

The non-compensatory rule follows from treating admitted requirements as necessary. Its defensibility therefore depends on the underlying necessity arguments, population boundaries, and acceptance criteria. Boundary critique makes these commitments open to examination, while requirements engineering and evidence assessment make their consequences traceable.

## 5.2. Equity, marginalization, and evidence sufficiency

Marginalization may occur before data assessment when institutional priorities, service access, or reporting arrangements determine whose circumstances are recorded. Midgley’s public health example demonstrates how such information boundaries can conceal unmet needs [36].

PH-DME addresses two related problems: potentially overlooked populations and inadequate evidence for populations already included. Boundary critique examines the former; group-specific, non-compensatory assessment addresses the latter. Missing evidence cannot justify removing an affected population.

From the perspective of AI democratization, PH-DME addresses an important dimension of equity-aware implementation: ensuring that population needs are explicitly considered when specifying and assessing AI-enabled decisions. Boundary critique, population-specific acceptance criteria, and non-compensatory readiness rules provide mechanisms for identifying potential exclusions and preventing favorable aggregate findings from concealing group-specific deficiencies. This emphasis is consistent with existing work on AI risk management, health equity across the AI lifecycle, and dataset bias [26,30,31,38]. These mechanisms support equity-aware decision-making but do not, by themselves, establish equitable access to AI or equitable health outcomes.

Data collection, linkage, weighting, or alternative estimation may address identified deficiencies, but their suitability requires decision-specific evidence. A justified change of objective may produce a different assessment profile; it cannot retrospectively repair an adverse finding under the original profile.

## 5.3. Implications for practice

PH-DME distinguishes corrective actions according to the source of an adverse finding. Demonstrated failure requires correction; an unevaluable criterion requires additional evidence or an appropriate assessment method; and a material boundary concern requires review of the governing commitments.

Existing purpose statements, lineage records, population denominators, and control documentation may provide assurance evidence, subject to their adequacy for the specified decision. Assigning accountable roles and reassessment triggers connects corrective actions to the operating window.

## 5.4. Risk, security and governance

Governance establishes who may approve, challenge, and revise the grounds for relying on data. Relating criteria to decision objectives and context is consistent with ISO 31000 [46]; the non-compensatory aggregation rule is PH-DME’s own.

Security-related readiness requires evidence of authorized access, integrity, recovery, and disclosure control throughout the operating window. An integrity alert may leave a criterion unevaluable despite continued data availability; demonstrated failure produces an insufficient finding. Recovery must establish that the restored data are current and trustworthy.

Reassessment distinguishes correction within an approved profile from reconsideration of its governing boundaries and criteria. Accepted changes generate a new profile version, while previous findings remain attributable to their original commitments. Authorization to act despite adverse readiness remains a separate accountable decision.

## 5.5. Limitations

PH-DME requires independent expert validation, inter-rater reliability testing, and prospective implementation. The documentary screen and constructed case demonstrate selected assessment procedures but do not establish operational feasibility, health benefit, or comparative superiority. Errors in non-compensatory assessment may delay otherwise supportable decisions.

The selective adaptation of boundary critique has not been evaluated through participatory public health practice. The constructed review illustrates alternative framings and their consequences but does not establish stakeholder representation, ethical legitimacy, or reliable identification of all affected populations.

The purposive review, comparator selection, and incomplete passage verification limit claims about catalog coverage and provenance. Of the 253 retained evidence records, 203 (80.2%) have recorded full-text or web-passage verification, while 50 have source-access or verification limitations affecting 42 of the 68 candidate requirements. Although every requirement has at least one checked, non-pending supporting evidence record, this does not establish support for every component of each complete obligation. Access to the exact editions and relevant passages of several normative instruments remained limited. The catalog therefore represents candidate requirements requiring independent validation. Transfer of the EEI approach from emergency preparedness to routine public health decisions also requires empirical examination. Internal computational verification addresses deterministic assessment rules, but the Class B requirements and AI justification procedure remain unevaluated in operational public health practice. Named-group readiness determinations have been demonstrated only with constructed evidence.

## 5.6. Future directions

Independent assessors should derive profiles for a prospectively specified decision and evaluate a common evidence package. Evaluation should distinguish disagreements about boundaries, necessity, and criteria from disagreements in applying approved criteria. Assessment effort, actionable findings, population omissions, and consequences of false favorable or adverse determinations should be recorded.

Maricopa County’s cooling-center program provides a candidate application using documented visitor and community surveys [47,48,49]. A pilot could compare PH-DME with a credible simpler approach when assessing evidence for evening opening at selected centers (Table S11). The boundary review should examine residents unable to access existing centers, rather than relying exclusively on visitor evidence.

Further studies should evaluate stakeholder participation, boundary challenges, AI justification, Class B requirements, and reassessment following source or operating-condition changes. Limited agreement, failure to identify consequential evidence gaps, or little incremental benefit would weaken the justification for PH-DME’s additional structure.

# 6. Conclusions

Public health data readiness depends on the decision, affected populations, and operating window. PH-DME integrates mission and requirements engineering with selected principles of critical systems thinking, translating critically examined boundaries into traceable information requirements, acceptance criteria, and evidence-based determinations.

The formative demonstrations illustrate limitations of documented source properties, the concealment of group-specific deficiencies by aggregate measures, and the consequences of alternative decision boundaries. Separating AI justification from readiness preserves accountability for both technological choice and evidence sufficiency.

PH-DME provides a methodological foundation for decision-specific data-readiness assessment and future computational implementation. By connecting justified AI use with population-specific evidence sufficiency, PH-DME offers a methodological contribution to responsible AI adoption and the equity-aware dimension of AI democratization in public health. Independent evaluation is required to establish its reliability, feasibility, and incremental value over existing approaches.

**Supplementary material:** Supplementary Sections S1–S12 provide the comparator analysis, source register and evidence records, standards crosswalk, information-condition cross-check, candidate resolutions, requirements catalog, assessment-record specification, documentary source screen, illustrative AI applications, constructed end-to-end assessment, proposed independent cooling-center application, and internal computational verification.

# Funding Support

This research received no external funding.

## Ethical Statement

Not applicable.

**Informed Consent Statement:** Not applicable.

## Data Availability Statement

The data supporting the findings of this study are available within the article and its Supplementary Materials.

## Conflicts of Interest

The authors declare no conflicts of interest.

## Abbreviations

The following abbreviations are used in this manuscript:

| | |
|---|---|
| AI | Artificial intelligence |
| CDC | Centers for Disease Control and Prevention |
| EEI | Essential element of information |
| EPHF | Essential public health function |
| FAIR | Findable, accessible, interoperable and reusable |
| FDA | U.S. Food and Drug Administration |
| HEAAL | Health Equity Across the AI Lifecycle |
| HEAL | Health Equity Assessment of Machine Learning Performance |
| IEC | International Electrotechnical Commission |
| ISO | International Organization for Standardization |
| NIST | National Institute of Standards and Technology |
| OECD | Organization for Economic Co-operation and Development |
| PH | Public health |
| PH-DME | Public Health Digital Mission Engineering |
| WHO | World Health Organization |